\documentclass[conference,compsoc]{IEEEtran}

\usepackage[T1]{fontenc}
\usepackage{amsmath,amssymb,amsthm}
\usepackage{booktabs,array}
\usepackage{graphicx}
\usepackage[section]{placeins}
\usepackage{xcolor}
\usepackage{algorithm}
\usepackage{algpseudocode}
\algrenewcommand\algorithmicrequire{\textbf{Input:}}
\algrenewcommand\algorithmicensure{\textbf{Output:}}
\usepackage[hidelinks]{hyperref}
\usepackage{cite}

\providecommand{\citep}[1]{\cite{#1}}
\providecommand{\citet}[1]{\cite{#1}}

\newtheorem{proposition}{Proposition}

\newtheorem{lemma}{Lemma}
\theoremstyle{definition}

\theoremstyle{remark}

\newcommand{\VG}{\textsc{St}}
\newcommand{\OP}{\textsc{Dw}}

\newcommand{\TraceFpCross}{68}
\newcommand{\TraceBfCross}{33}
\newcommand{\TraceTfCross}{79}

\newcommand{\GradientBfAgreement}{94.4}
\newcommand{\XcitBfAgreement}{93.9}
\newcommand{\XcitBfRepairAgreement}{99.2}

\providecommand{\NumModels}{}\renewcommand{\NumModels}{eleven}

\providecommand{\NumCheckMissed}{}\renewcommand{\NumCheckMissed}{166}
\providecommand{\NumCheckGained}{}\renewcommand{\NumCheckGained}{24}
\providecommand{\NumCheckBfMissed}{}\renewcommand{\NumCheckBfMissed}{626}
\providecommand{\NumCheckBfGained}{}\renewcommand{\NumCheckBfGained}{3}
\providecommand{\DeltaFpNone}{}\renewcommand{\DeltaFpNone}{+22.6}

\providecommand{\DeltaFpVG}{}\renewcommand{\DeltaFpVG}{+0.6}
\providecommand{\DeltaBfLateTwenty}{}\renewcommand{\DeltaBfLateTwenty}{+7.1}
\providecommand{\DeltaBfLateForty}{}\renewcommand{\DeltaBfLateForty}{+4.1}
\providecommand{\DeltaFpLateTwenty}{}\renewcommand{\DeltaFpLateTwenty}{+1.7}
\providecommand{\DeltaFpStTen}{}\renewcommand{\DeltaFpStTen}{+3.6}
\providecommand{\DeltaFpStSixty}{}\renewcommand{\DeltaFpStSixty}{+1.1}
\providecommand{\DeltaBfNone}{}\renewcommand{\DeltaBfNone}{+128.7}

\providecommand{\DeltaBfVGNoOp}{}\renewcommand{\DeltaBfVGNoOp}{+7.8}
\providecommand{\DeltaBfVG}{}\renewcommand{\DeltaBfVG}{+0.1}

\providecommand{\DeltaTfCheck}{}\renewcommand{\DeltaTfCheck}{-0.1}
\providecommand{\VGFpRuns}{}\renewcommand{\VGFpRuns}{14}
\providecommand{\VGFpMissed}{}\renewcommand{\VGFpMissed}{27}
\providecommand{\VGFpGained}{}\renewcommand{\VGFpGained}{19}
\providecommand{\VGFpP}{}\renewcommand{\VGFpP}{0.30}

\providecommand{\FirstTwentyMissed}{}\renewcommand{\FirstTwentyMissed}{45}
\providecommand{\FirstTwentyGained}{}\renewcommand{\FirstTwentyGained}{5}
\providecommand{\VGFpInterval}{}\renewcommand{\VGFpInterval}{[-0.4, +1.5]}
\providecommand{\VGBfInterval}{}\renewcommand{\VGBfInterval}{[-1.4, +1.7]}
\providecommand{\LateInterval}{}\renewcommand{\LateInterval}{[+0.7, +2.6]}

\providecommand{\InVGBfMissed}{}\renewcommand{\InVGBfMissed}{7}
\providecommand{\InVGBfGained}{}\renewcommand{\InVGBfGained}{2}
\providecommand{\InVGBfP}{}\renewcommand{\InVGBfP}{0.18}
\providecommand{\InDeltaNoneFp}{}\renewcommand{\InDeltaNoneFp}{+9.2}
\providecommand{\InDeltaNoneBf}{}\renewcommand{\InDeltaNoneBf}{+47.8}
\providecommand{\InDeltaLateFp}{}\renewcommand{\InDeltaLateFp}{+3.0}
\providecommand{\InDeltaLateBf}{}\renewcommand{\InDeltaLateBf}{+12.2}
\providecommand{\InDeltaVGFp}{}\renewcommand{\InDeltaVGFp}{+0.6}
\providecommand{\InDeltaVGBf}{}\renewcommand{\InDeltaVGBf}{+1.0}
\providecommand{\InVGBfInterval}{}\renewcommand{\InVGBfInterval}{[-0.2, +2.2]}
\providecommand{\InVGFpInterval}{}\renewcommand{\InVGFpInterval}{[-0.4, +1.6]}

\providecommand{\SeedNetPairs}{}\renewcommand{\SeedNetPairs}{26}
\providecommand{\SeedNetMedian}{}\renewcommand{\SeedNetMedian}{2}
\providecommand{\SeedNetMax}{}\renewcommand{\SeedNetMax}{6}

\providecommand{\PromAllWithoutMissed}{}\renewcommand{\PromAllWithoutMissed}{61}
\providecommand{\PromAllWithoutGained}{}\renewcommand{\PromAllWithoutGained}{2}
\providecommand{\PromAllWithMissed}{}\renewcommand{\PromAllWithMissed}{5}
\providecommand{\PromAllWithGained}{}\renewcommand{\PromAllWithGained}{7}
\providecommand{\PromLateWithoutMissed}{}\renewcommand{\PromLateWithoutMissed}{117}
\providecommand{\PromLateWithoutGained}{}\renewcommand{\PromLateWithoutGained}{2}
\providecommand{\PromLateWithMissed}{}\renewcommand{\PromLateWithMissed}{13}
\providecommand{\PromLateWithGained}{}\renewcommand{\PromLateWithGained}{6}

\providecommand{\VGSpeedFp}{}\renewcommand{\VGSpeedFp}{0.95--1.25}

\providecommand{\LateSpeedFp}{}\renewcommand{\LateSpeedFp}{1.43--1.97}
\providecommand{\NativeSpeedFp}{}\renewcommand{\NativeSpeedFp}{1.63--2.51}
\providecommand{\NativeSpeedTf}{}\renewcommand{\NativeSpeedTf}{0.91--1.50}
\providecommand{\ScopeNativeFp}{}\renewcommand{\ScopeNativeFp}{+3$ to $+17}
\providecommand{\ScopeNativeBf}{}\renewcommand{\ScopeNativeBf}{+30$ to $+60}

\providecommand{\ScopeFailBf}{}\renewcommand{\ScopeFailBf}{ResNet-18 and ResNet-50}

\providecommand{\NativeTf}{}\renewcommand{\NativeTf}{0.00--0.06}
\providecommand{\NativeFp}{}\renewcommand{\NativeFp}{0.04--0.58}
\providecommand{\NativeBf}{}\renewcommand{\NativeBf}{0.39--5.16}

\providecommand{\GSINsixFpthirtytwoRobust}{1732}

\providecommand{\GSINsixFpsixteenRobust}{1749}
\providecommand{\GSINsixFpsixteenMissed}{17}

\providecommand{\GSINsixFpsixteenZero}{0.205}
\providecommand{\GSINsixScaledRobust}{1748}
\providecommand{\GSINsixScaledMissed}{16}

\providecommand{\GSINsixScaledZero}{0.041}

\providecommand{\GSINsixScale}{64}

\providecommand{\GSINsevenScale}{16}

\begin{document}

\title{When Low Precision Weakens Adversarial Attacks:\\
Analysis and Targeted Corrections}

\author{\IEEEauthorblockN{Erh-Chung Chen and Che-Rung Lee}
\IEEEauthorblockA{National Tsing Hua University}}

\maketitle

\begin{abstract}
Adversarial attacks induce misclassification through small changes to model inputs. Their success rate is a practical measure of model robustness. Modern GPUs can accelerate these attacks with reduced-precision arithmetic, but numerical errors can weaken the search and lead to inflated robustness estimates, much as obfuscated gradients do. Robustness benchmarks such as RobustBench conventionally run attacks in FP32. We examine why reduced precision weakens attacks and how to retain its speed advantage while preserving attack success relative to FP32. Decomposing the loss gap into evaluation error at a fixed candidate and error from a changed search path shows that rounded decision values discard adversarial examples during the search, and that in BF16 rounding amplified before sensitive normalization layers misdirects it. Guided by this analysis, we compute the values behind the attack's decisions in FP32 while keeping the gradient computation in low precision, and run the operators that feed sensitive normalization layers in higher precision. Successes found during the search usually persist into the final updates, when loss comparisons are also least reliable. Limiting value correction to those updates recovers most of its benefit and retains most of the low-precision speedup. We evaluate attack strength and cost using the gradient-based attacks of AutoAttack on \NumModels{} RobustBench models across CIFAR-10, CIFAR-100 and ImageNet, in TF32, FP16 and BF16. The refined schedule runs at close to the native low-precision speed while essentially preserving the attack success rate of the FP32 attack, and correcting every update matches the FP32 attack on almost all evaluated models, which confirms the analysis.
\end{abstract}


\section{Introduction}
\label{sec:intro}

Small perturbations to model inputs can induce misclassification, a property that adversarial attacks exploit \citep{szegedy2014intriguing,chen2024overload}. Defenses include adversarial training, which trains models on adversarial examples, and methods based on input transformations or randomization \citep{madry2018towards,athalye2018obfuscated,chen2024data}. Some defenses can produce obfuscated gradients that hinder gradient-based attacks and make models appear more robust than they are \citep{athalye2018obfuscated}. Reliable robustness assessment is therefore crucial for evaluating these defenses, with attack success rate (ASR) serving as a practical metric.

These evaluations are costly because attacks repeatedly run forward and backward passes, with about a thousand passes for each image that resists the attack. Reduced-precision arithmetic can lower that cost on modern GPUs. Our measurements, however, show that FP16 and BF16 attacks achieve lower ASR than the FP32 attack, even after FP32 verification of the returned inputs. FP32 attack computation remains the standard reference, as in AutoAttack and the RobustBench leaderboard \citep{croce2020autoattack,croce2021robustbench}. To retain the speed of reduced precision and preserve ASR relative to FP32, we ask \emph{which computations can run at lower precision, and which require higher precision?}

Prior work has addressed parts of this problem. Limited gradient precision during evaluation can overestimate robustness \citep{andriushchenko2020understanding}, and summing rather than averaging the batch loss mitigates batch-dependent weakening of 16-bit attacks \citep{redgrave2023batch}. Our goal is a faster attack. Unlike alternative objective functions such as MIFPE \citep{gupta2022improved,yu2023efficient,yu2025relative}, which replace the attack's loss to make the attack stronger, our corrections keep the attack's objective and search unchanged and change only its arithmetic, so the paired comparison with the FP32 attack isolates the effect of arithmetic. Reliable low-precision assessment also requires accounting for errors throughout the iterative search.

\begin{figure*}[t]
\centering
\includegraphics[width=\textwidth]{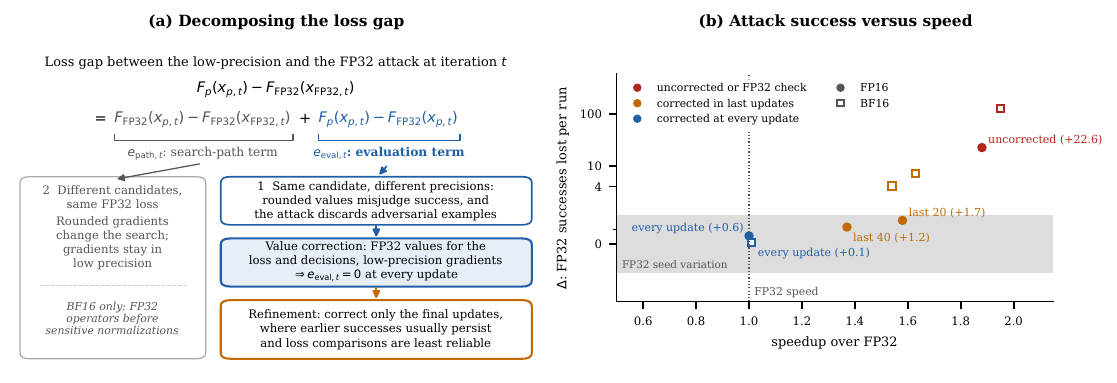}
\caption{Overview. (a)~The loss gap splits into a search-path term (2) and an evaluation term (1). Value correction removes the evaluation term while gradients stay in low precision; the refined schedule applies it only in the final updates; in BF16, operators feeding sensitive normalizations run in FP32. (b)~FP32 successes lost per run ($\Delta$, symmetric log scale) against the median speedup over FP32 on the seven CIFAR model pairs (BF16 corrections include \OP{} on XCiT-S12). Grey band: median difference between two FP32 seeds.}
\label{fig:overview}
\end{figure*}

We theoretically analyze the root causes of attack weakening by decomposing the loss gap between low-precision and FP32 attacks at the same iteration (Figure~\ref{fig:overview}(a)). Adding and subtracting the FP32 loss at the low-precision candidate splits this gap into two terms. The \emph{evaluation term} compares low-precision and FP32 losses at the same candidate, capturing errors in the values used to decide whether it is adversarial and which candidate to keep and return. The \emph{search-path term} compares the FP32 losses at the two attacks' candidates, measuring how far rounded gradients have moved the search. The two terms weaken the attack differently. On a given search path, rounded decisions can only lose adversarial examples: they miss successes or keep false ones, and checking the returned input in FP32 rejects false successes but cannot recover discarded ones. A rounded gradient, in contrast, can flip the sign of a step only in entries smaller than its error, where the step gains little. The decomposition thus suggests an answer to our question, which the experiments test: higher precision is needed mainly in the values behind the attack's decisions, while the gradient can stay in low precision.

Guided by this decomposition, straight-through value correction (\VG{}) removes the evaluation term at every update: loss and decisions use FP32 logits, while gradients flow through the low-precision model. The extra FP32 forward pass at every update, however, removes most of the speedup. Most of the benefit can be obtained late in the run. A candidate that has crossed the decision boundary usually stays across it in the following updates, so FP32 success decisions in the final updates still recognize most successes that earlier rounded decisions missed. The final updates are also where loss comparisons, which halve the step and select the best candidate, are least reliable: such a comparison is guaranteed correct when the loss change exceeds twice the evaluation error, and as the attack converges, its loss changes shrink while the evaluation error, which scales with the loss value, does not. This motivates a refinement: \VG{}-$K$ applies value correction only in the final $K$ updates of each run, reducing FP32 recomputation. Figure~\ref{fig:overview}(b) shows the resulting trade-off between ASR and speed. A minor adjustment addresses BF16 models whose normalization layers amplify input rounding enough to misdirect the search: operator promotion (\OP{}) runs the operators feeding these layers in FP32.

We evaluate the corrections with the gradient-based attacks of AutoAttack on \NumModels{} RobustBench models across CIFAR-10, CIFAR-100 and ImageNet, in TF32, FP16 and BF16. Correcting the attack's values only in its last 20 updates (\VG{}-20) runs at close to the native low-precision speed while essentially preserving the attack success rate of the FP32 attack; this is the setting we recommend. Correcting the values at every update matches FP32 on almost all evaluated models, which confirms the analysis; it misses a few successes only in BF16 on two ImageNet ResNets, whose gradient error is not concentrated in an operator that \OP{} can promote. Where a result must match the FP32 attack, the FP32 attack itself or, on GPUs with TF32, the TF32 attack with FP32 verification remains the reference. Because the corrections change only the arithmetic of a chosen attack, they complement methods that make evaluation cheaper by changing the search itself.

Our contributions are:
\begin{itemize}
 \item \textbf{A loss-gap analysis of low-precision attacks.} We split the loss gap between a low-precision and the FP32 attack into an evaluation term, the error of the values at a fixed candidate, and a search-path term, the effect of rounded gradients on where the search goes. From this split we derive where precision is needed: on a fixed search path, rounded decisions can only lose verified successes (Lemma~\ref{prop:bias}); a rounded gradient can flip a step only in coordinates whose gradient is smaller than its error (Lemma~\ref{lem:gradient-step}); loss comparisons lose their guarantee as the attack converges; and in BF16, cancellation at a normalization amplifies rounding by a factor $\kappa$ that one forward pass measures. 
 \item \textbf{Corrections derived from the analysis.} Value correction (\VG{}) removes the evaluation term by giving the attack FP32 logit values while its gradient stays in 16-bit precision. The refined schedule \VG{}-$K$ applies it only in the final updates, where earlier successes persist, and runs at close to the native low-precision speed while essentially preserving the attack success rate of the FP32 attack. Operator promotion (\OP{}) prevents the BF16 amplification at its source. A cost model bounds the speedup of any correction by that of the uncorrected attack.
 \item \textbf{A paired evaluation that tests the predictions.} An image-by-image comparison with the FP32 attack, calibrated against the variation between FP32 seeds, shows that output verification does not remove the weakening. On \NumModels{} models in TF32, FP16 and BF16, correcting every update matches the FP32 attack on almost all models, which confirms the analysis, and ablations test the four hypotheses that the analysis derives (H1--H4, Section~\ref{sec:channels}).
\end{itemize}

\section{Background and Related Work}
\label{sec:background}

\subsection{Iterative attacks}
\label{sec:bg-attacks}

For a classifier $f_\theta$, a clean image $x_0$ with label $y$ and radius $\epsilon$, the admissible set is $\mathcal X=\{x\in[0,1]^d:\|x-x_0\|_\infty\le\epsilon\}$. An attack seeks a misclassified input within $\mathcal X$ by increasing the loss $F(x)=\ell(f_\theta(x),y)$. The robust accuracy reported by an attack is an upper bound on true robust accuracy; weakening the attack loosens this bound. Under a computation policy $p$, let $g_p(x)$ be the numerical input gradient and $x_{p,t}$ the candidate after $t$ updates. Starting from a random candidate $x_{p,0}\in\mathcal X$, a representative projected sign update is
\begin{equation}
 x_{p,t+1}=\Pi_{\mathcal X}\bigl(x_{p,t}+\alpha_t\operatorname{sign}(g_p(x_{p,t}))\bigr),
 \label{eq:attack-update}
\end{equation}
where $\alpha_t$ is the step size and the projection $\Pi_{\mathcal X}$ keeps the candidate in $\mathcal X$.

Auto-PGD (APGD) \citep{croce2020autoattack} adjusts the step size of this update. It compares losses to decide when to halve $\alpha_t$ and when to restart from the best iterate, and it stores every candidate it classifies as misclassified, so a success found early is returned even if later iterates move away. AutoAttack first runs APGD-CE, which increases the cross-entropy loss, and then APGD-T, which increases a targeted loss on the images still classified correctly; \textbf{we study these two gradient-based attacks.} Each iteration also computes logit and loss values that drive the attack's \emph{decisions}: whether the candidate is misclassified, which candidate to keep and when to shrink the step. Precision thus influences both the update and the decisions governing the returned input.

\subsection{Reliable and efficient evaluation}
Prior evaluations have overstated robustness because of weak attacks and obfuscated gradients \citep{athalye2018obfuscated,uesato2018risk,tramer2020adaptive}. Evaluation guidelines therefore call for checks of attack strength and convergence \citep{carlini2019evaluating}. AutoAttack combines APGD with complementary parameter-free attacks, while RobustBench standardizes models and their evaluation \citep{croce2020autoattack,croce2021robustbench}.

Most methods that make evaluation faster change the search: minimum-margin attacks and Adaptive AutoAttack select targets or attacks \citep{gao2022minimum,liu2022practical}, AutoAE builds attack ensembles under an iteration budget \citep{liu2023autoae}, and constraint relaxation temporarily widens the search region \citep{pan2025constraint}. Our corrections retain the attack and change only its arithmetic, allowing them to be combined with these methods; we have not evaluated such combinations.

Other work changes the attack's objective to obtain a stronger attack. Temperature and Jacobian-based scaling restore the vanishing gradients of quantized networks \citep{gupta2022improved}, and MIFPE \citep{yu2023efficient} and its extension T-MIFPE \citep{yu2025relative} replace the cross-entropy loss with a loss computed from rescaled logits. These alternative objective functions pursue attack strength, not speed. The new loss is a different function of the logits, so the attack follows a different search path and is compared with an FP32 attack that uses the same loss. In Section~\ref{sec:rq1} we use MIFPE's loss as a second reference for the FP32 attack.

\subsection{Floating-point formats and mixed precision}
\label{sec:bg-formats}

A floating-point representation consists of a sign, an exponent and a fraction. The exponent bits set the \emph{range}, the smallest and largest magnitudes the format can hold; the fraction bits set the \emph{resolution}, the relative spacing between neighbouring numbers. Table~\ref{tab:precision-formats} lists these properties for the formats considered here. Its last column is the unit roundoff $u=2^{-(m+1)}$ for $m$ fraction bits: rounding a value to the nearest representable number changes it by a relative error of at most $u$. This bound applies only to normal values whose magnitudes lie within the format's range. Smaller values lose precision gradually and eventually underflow to zero, and $u$ does not bound this loss.

FP16 has fewer bits of both kinds than FP32. Its smallest normal magnitude is $2^{-14}\approx6\times10^{-5}$, and its rounding error is at most about $0.05\%$. BF16 keeps the eight exponent bits of FP32 and therefore its range, but with seven fraction bits its rounding error can reach about $0.4\%$, eight times that of FP16 \citep{kalamkar2019bfloat16}. A wider range thus does not imply finer resolution: FP16 is more likely to lose small values, and BF16 rounds every value more coarsely. TF32, shown in the last row, is not a storage format. It is the precision to which GPU tensor cores round the inputs of a matrix multiplication.

\begin{table}[!t]
\centering\footnotesize\setlength{\tabcolsep}{4pt}
\begin{tabular}{lrrc}
\toprule
Format & Exponent bits & Fraction bits & Unit roundoff $u$ \\
\midrule
FP32 & 8 & 23 & $2^{-24}$ \\
FP16 & 5 & 10 & $2^{-11}$ \\
BF16 & 8 & 7 & $2^{-8}$ \\
TF32 (matmul inputs) & 8 & 10 & $2^{-11}$ \\
\bottomrule
\end{tabular}
\caption{Floating-point formats (normal values, round to nearest).}
\label{tab:precision-formats}
\end{table}

Mixed-precision execution rounds a value in at least three places: when it is converted to a lower-precision input, inside the arithmetic of a kernel, and when an operator stores its output. TF32 rounds only the inputs of matrix multiplications and keeps every tensor in FP32 \citep{pytorch_numerical_docs}. PyTorch autocast instead assigns precision per operator, so an FP32 operator can still receive an input stored in low precision by an earlier operator \citep{pytorch_amp_docs}. Casting that input back to FP32 cannot restore the information already lost; the error must be prevented where it occurs.

\subsection{Numerical error in attacks and its correction}
Floating-point error can undermine robustness verification and certification \citep{jia2021exploiting,jin2024around,voracek2023sound}, and GPU nondeterminism can flip classifications near decision boundaries \citep{shanmugavelu2025robustness}. Low precision also speeds attack generation during adversarial training \citep{ganesan2024empatic,hussain2025layering}, where the goal is a robust model rather than a faithful evaluation.

Within attack evaluation, limited gradient precision can lead to overestimated robustness \citep{andriushchenko2020understanding}. Averaging rather than summing batch losses weakens 16-bit attacks as the batch grows \citep{redgrave2023batch}; APGD already sums per-image losses. Our goal is a faster attack with the strength of the standard one. Our corrections keep the objective, the loss and the search algorithm of the attack unchanged and change only where its existing computations are rounded, so the corrected attack is the standard attack up to arithmetic, and its paired difference from the FP32 attack measures what rounding still changes. Table~\ref{tab:positioning} contrasts this with the other approaches: the goal of each, what it changes, and whether it keeps the standard objective and search.

\begin{table}[!t]
\centering\footnotesize\setlength{\tabcolsep}{3pt}
\begin{tabular}{@{}>{\raggedright\arraybackslash}p{2.7cm}l>{\raggedright\arraybackslash}p{2.7cm}c@{}}
\toprule
Approach & Goal & What it changes & \shortstack{Same\\objective} \\
\midrule
Faster search \citep{gao2022minimum,liu2022practical,liu2023autoae,pan2025constraint} & speed & targets, attacks or search region & -- \\
Alternative objectives \citep{gupta2022improved,yu2023efficient,yu2025relative} & strength & the loss (rescaled logits) & -- \\
\VG{}, \VG{}-$K$, \OP{} (ours) & speed & rounding of values and operators & \checkmark \\
\bottomrule
\end{tabular}
\caption{Existing approaches compared with ours.}
\label{tab:positioning}
\end{table}

Mixed-precision numerical methods pair low-precision computation with high-precision correction \citep{carson2018accelerating}, and componentwise error analysis can identify inference computations that need higher precision \citep{elarar2025mixed}. Straight-through estimators \citep{bengio2013estimating} and BPDA \citep{athalye2018obfuscated} use one computation in the forward pass and another in the backward pass. Unlike autocast, which computes the loss in FP32 from rounded logits, \VG{} takes its logit values from a separate FP32 forward pass. \VG{} and \OP{} apply high-precision correction to attack decision values and operators feeding sensitive normalizations, while retaining low-precision gradients to reduce cost.

\section{Measuring the Weakening}
\label{sec:problem}

Rounding inside an attack can alter the candidates it visits and cause it to discard an adversarial example already found. Checking the returned input in FP32 cannot recover either kind of lost success. We begin with a pilot study that compares low-precision and FP32 attacks image by image. The observations show that FP16 and BF16 weaken the attack even when returned inputs are verified in FP32. Their computational advantage motivates the analysis that follows: locating the numerical errors responsible for the lost successes.

\subsection{Missed and gained successes}
\label{sec:missed}

For a computation policy $p$ (FP32, TF32, FP16 or BF16), let $z_p(x)$ be the logits of the classifier $f_\theta$ computed under $p$ at input $x$, and let $h_p(x)=\arg\max_j z_{p,j}(x)$ be the class it predicts. The FP32 rule $h_{\mathrm{FP32}}$ is the reference, and $\mathcal I$ indexes the clean images $x_i$ that it classifies correctly. On the same classifier and attack budget, policy $p$ returns $x^{\mathrm{ret}}_{p,i}$ for image $i$ with label $y_i$ and admissible set $\mathcal X_i$. Define
\begin{equation}
 \begin{aligned}
 S_{p,i}&=\mathbf 1\{x^{\mathrm{ret}}_{p,i}\in\mathcal X_i,\ h_{\mathrm{FP32}}(x^{\mathrm{ret}}_{p,i})\ne y_i\},\\
 \mathcal M&=\{i\in\mathcal I:S_{\mathrm{FP32},i}=1,\ S_{p,i}=0\},\\
 \mathcal G&=\{i\in\mathcal I:S_{\mathrm{FP32},i}=0,\ S_{p,i}=1\}.
 \end{aligned}
 \label{eq:missed-success}
\end{equation}
A success counts only if the FP32 classifier misclassifies the returned input, so an apparent success confined to the low-precision classifier does not count. $\mathcal M$ contains the \emph{missed successes}, images the FP32 attack breaks but policy $p$ does not, and $\mathcal G$ the \emph{gained successes}, images that only policy $p$ breaks. Their difference $\Delta=|\mathcal M|-|\mathcal G|$ is the number of extra images that policy $p$ reports as robust;\textbf{ a positive $\Delta$ means a weaker attack}. Equal robust accuracy can hide $|\mathcal M|=|\mathcal G|>0$, and a gained image does not compensate for a missed one: the missed image is a vulnerability that the evaluation no longer reports.

\subsection{Low precision weakens the attack}
\label{sec:pilot-native}

Running the whole attack in FP16 or BF16 makes it weaker on every model we test, whereas TF32 stays close to FP32. Table~\ref{tab:native} reports this comparison for the uncorrected attack (\emph{Native}). For each model, the FP32 column gives the robust accuracy that the FP32 attack reports, and the TF32, FP16 and BF16 columns give the change, averaged over its runs, when the same attack runs in that format; a positive change means that the attack breaks fewer images. TF32, which rounds only the inputs of matrix multiplications, changes robust accuracy by \NativeTf{} points. Its attack differs from FP32, but remains close enough to serve as a practical reference. FP16 and BF16 raise robust accuracy on every model, by \NativeFp{} and \NativeBf{} points, and most on the vision transformer XCiT-S12.

\begin{table}[!t]
\centering\footnotesize\setlength{\tabcolsep}{3.5pt}
\begin{tabular}{@{}llrrrr@{}}
\toprule
 & & \multicolumn{4}{c}{Robust accuracy (\%)} \\
\cmidrule(l){3-6}
Model & Data & FP32 & TF32 & FP16 & BF16 \\
\midrule
WRN-34-10~\cite{chen2021ltd} & CIFAR-10 & 56.9 & $+0.03$ & $+0.07$ & $+0.43$ \\
ResNet-18~\cite{addepalli2022efficient} & CIFAR-10 & 52.5 & $+0.02$ & $+0.04$ & $+0.39$ \\
ResNet-50~\cite{engstrom2019robustness} & CIFAR-10 & 49.3 & $+0.00$ & $+0.09$ & $+0.44$ \\
XCiT-S12~\cite{debenedetti2023light} & CIFAR-10 & 56.1 & $+0.05$ & $+0.55$ & $+2.77$ \\
WRN-34-10~\cite{chen2021ltd} & CIFAR-100 & 30.6 & $+0.06$ & $+0.09$ & $+0.65$ \\
ResNet-18~\cite{addepalli2022efficient} & CIFAR-100 & 27.7 & $+0.04$ & $+0.10$ & $+0.68$ \\
XCiT-S12~\cite{debenedetti2023light} & CIFAR-100 & 32.2 & $+0.04$ & $+0.58$ & $+5.16$ \\
Swin-L~\cite{xu2026mimir} & ImageNet & 59.7 & $+0.00$ & $+0.12$ & $+0.60$ \\
ResNet-18~\cite{salman2020adversarially} & ImageNet & 25.3 & $+0.06$ & $+0.22$ & $+1.20$ \\
ResNet-50~\cite{salman2020adversarially} & ImageNet & 34.7 & $+0.00$ & $+0.34$ & $+1.04$ \\
WRN-50-2~\cite{salman2020adversarially} & ImageNet & 38.1 & $+0.02$ & $+0.06$ & $+0.98$ \\
\bottomrule
\end{tabular}

\caption{Robust accuracy of the uncorrected attack.}
\label{tab:native}
\end{table}

\subsection{FP32 verification is not enough}
\label{sec:verification}

A natural remedy is to check the attack's output in FP32. We compare two procedures that run the same low-precision attacks and differ only in how they accept the candidate each attack returns. \emph{Native} accepts the candidate if the low-precision classifier $h_p$ misclassifies it; \emph{Verify} accepts it only if the FP32 classifier $h_{\mathrm{FP32}}$ does. An image whose candidate is not accepted goes on to the next attack. The check converts nothing: the input and its perturbation always stay in FP32, and only the model runs in low precision. Verify thus guards against \emph{false successes}, candidates that only the low-precision classifier misclassifies. Native accepts such a candidate and stops attacking the image, yet Equation~\eqref{eq:missed-success} does not count it as a success.

Table~\ref{tab:pilot} compares both procedures with the FP32 attack image by image, with counts pooled over runs separately for the seven CIFAR and the four ImageNet models. Each cell reads $+|\mathcal M|$ / $-|\mathcal G|$, so the two numbers add up to the net change in robust images. Verify misses fewer successes than Native, but in FP16 and BF16 it still misses far more than it gains: \NumCheckMissed{} against \NumCheckGained{} in FP16 on CIFAR, and \NumCheckBfMissed{} against \NumCheckBfGained{} in BF16. On ImageNet it gains none in either format. Only in TF32 are the two counts balanced.

\begin{table}[!t]
\centering\footnotesize\setlength{\tabcolsep}{5pt}
\begin{tabular}{@{}lrrrr@{}}
\toprule
 & \multicolumn{2}{c}{CIFAR} & \multicolumn{2}{c}{ImageNet} \\
\cmidrule(lr){2-3}\cmidrule(l){4-5}
Format & Native & Verify & Native & Verify \\
\midrule
TF32 & $+41$ / $-10$ & $+19$ / $-20$ & $+6$ / $-2$ & $+4$ / $-2$ \\
FP16 & $+311$ / $-17$ & $+166$ / $-24$ & $+37$ / $0$ & $+24$ / $0$ \\
BF16 & $+1163$ / $-5$ & $+626$ / $-3$ & $+191$ / $0$ & $+129$ / $0$ \\
\bottomrule
\end{tabular}

\caption{Missed ($+$) and gained ($-$) FP32 successes, summed over runs.}
\label{tab:pilot}
\end{table}

These remaining misses arise before the check acts. Verify sees only the candidate that each attack returns, while every iteration inside the attack still decides from low-precision logits whether the current candidate is misclassified, which candidate to store and when to shrink the step. A rounded decision can overlook a candidate that the FP32 classifier would misclassify, and rounding also steers the search away from adversarial inputs that the FP32 attack finds. Output verification can reject what the attack returns, but it cannot recover what the attack never returns. 

\section{Where Rounding Matters}
\label{sec:analysis}
\label{sec:theory}

FP16 and BF16 store each value in half the bits of FP32, so they can in principle make the attack about twice as fast. \textbf{Our goal is therefore to run most of the attack in FP16 or BF16 while preserving the FP32 attack's success.} Since output verification cannot recover lost successes (Section~\ref{sec:verification}), the errors must be corrected inside the attack, which first requires knowing where they arise. We split the loss gap between the low-precision and the FP32 search into two terms and derive from them the sources of error that can weaken the attack; Appendix~\ref{app:proofs} contains the proofs.

\subsection{Splitting the loss gap}
\label{sec:channels}

Let $F_p(x)$ be the loss that policy $p$ computes at a candidate $x$, and let $x_{p,t}$ and $x_{\mathrm{FP32},t}$ be the candidates of the low-precision and the FP32 search after $t$ updates. We compare the two searches at the same iteration through their loss. Their loss gap is the left side of Equation~\eqref{eq:objective-gap-sources}; with the three losses $A$, $B$ and $C$ defined below the equation, it is $C-A$. Adding and subtracting $B$, the FP32 loss at the low-precision candidate, splits the gap into two terms:
\begin{equation}
 \begin{aligned}
 F_p(x_{p,t})-F_{\mathrm{FP32}}(x_{\mathrm{FP32},t})&=\underbrace{B-A}_{e_{\mathrm{path},t}}+\underbrace{C-B}_{e_{\mathrm{eval},t}},\\
 \text{where}\quad A&=F_{\mathrm{FP32}}(x_{\mathrm{FP32},t}),\\
 B&=F_{\mathrm{FP32}}(x_{p,t}),\\
 C&=F_p(x_{p,t}).
 \end{aligned}
 \label{eq:objective-gap-sources}
\end{equation}
The path term $e_{\mathrm{path},t}=B-A$ evaluates two candidates with one computation, so it measures how far rounding has moved the search. The evaluation term $e_{\mathrm{eval},t}=C-B$ evaluates one candidate with two computations, so it measures the error in the loss that the attack computes at the point it has reached.

\begin{figure}[!t]
\centering
\includegraphics[width=\linewidth]{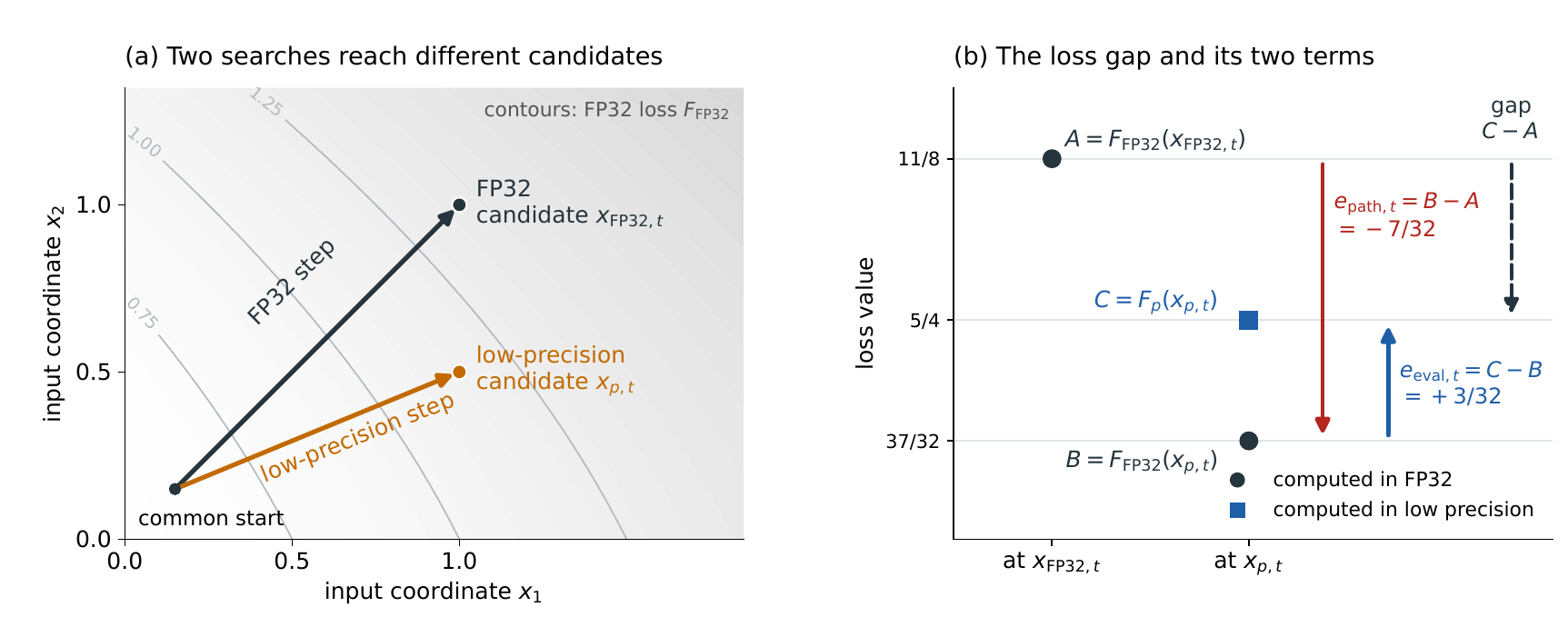}
\caption{The two terms of Equation~\eqref{eq:objective-gap-sources} on a constructed example.}
\label{fig:loss-gap-geometry}
\end{figure}

Figure~\ref{fig:loss-gap-geometry} illustrates Equation~\eqref{eq:objective-gap-sources} on a constructed two-dimensional example. In panel (a), both searches start from the same point; the FP32 step reaches $x_{\mathrm{FP32},t}$, the low-precision step reaches $x_{p,t}$, and the contours show the FP32 loss. Panel (b) plots $A$, $B$ and $C$, so the gap $C-A$ appears as the sum of the path term $B-A$ and the evaluation term $C-B$. Here the terms have opposite signs and partially cancel, so a small loss gap can conceal both a changed candidate and an inaccurate evaluation.

The two terms correspond to paths 1 and 2 of Figure~\ref{fig:overview}(a). The \emph{evaluation term} (path 1) acts at a fixed candidate: rounded logits decide whether the candidate is adversarial and which candidate the attack keeps and returns. The \emph{search-path term} (path 2) moves the candidate: the rounded gradient sets the next step. Sections~\ref{sec:decisions}--\ref{sec:underflow} examine four sources of weakening, one in the evaluation term and three in the search-path term. Each subsection ends with a hypothesis that Section~\ref{sec:ablations} tests:
\begin{itemize}
 \item \textbf{Rounded decisions} (evaluation term, Section~\ref{sec:decisions}). \emph{H1}: correcting the values behind the decisions at every update removes the weakening; correcting them only in the first or the last updates does not.
 \item \textbf{Gradient errors} (search-path term, Section~\ref{sec:backward}). \emph{H2}: where rounding corrupts the network's part of the gradient, correcting the values alone leaves the attack weaker than FP32.
 \item \textbf{Sensitive normalizations} (search-path term, Section~\ref{sec:rounding}). \emph{H3}: running the operator that feeds a sensitive normalization in FP32 removes the weakening that remains after the values are corrected; models without a sensitive normalization need no promotion.
 \item \textbf{Gradient underflow} in FP16 (search-path term, Section~\ref{sec:underflow}). \emph{H4}: scaling the gradient removes most of the zero entries, but the weakening remains.
\end{itemize}

\subsection{Rounded decisions}
\label{sec:decisions}

Rounded logits enter two decisions of the evaluation term: whether a candidate is adversarial, and whether a new loss is the best so far. The two decisions fail at different times, and this difference leads to H1.

To recognize a success, the attack uses the logits $z_p(x)$ of Section~\ref{sec:missed} and calls $x$ adversarial when the margin $z_y-\max_{j\ne y}z_j$ is negative. If $\|z_p(x)-z_{\mathrm{FP32}}(x)\|_\infty\le\varepsilon_z$, the computed margin differs from the FP32 margin by at most $2\varepsilon_z$ plus the rounding error of forming it (Appendix~\ref{app:proofs}). A success decision can therefore err only for candidates near the FP32 decision boundary, which is exactly where the attack drives its candidates. Holding the candidate paths fixed isolates what these decisions do to the successes that the attack stores and returns:

\begin{lemma}[Rounded bookkeeping only loses successes]
\label{prop:bias}
If a reference-decision procedure and an inexact-decision procedure share all candidate paths, decisions affect only which candidates are stored, kept and returned and when the search stops, and the reference procedure keeps a verified success once it reaches one, then every image broken by the inexact procedure after FP32 verification is also broken by the reference procedure.
\end{lemma}

A rounded decision can miss a success that the attack has reached, or store a false one that FP32 verification later rejects; neither adds a verified success. The lemma formalizes the first cause of the misses that Verify leaves in Section~\ref{sec:verification}; the second, a changed search path, lies outside it.

Loss comparisons decide when to halve the step and which iterate is the best so far. Let $L_t,L_{t+1}$ be the FP32 losses at consecutive candidates $x_t,x_{t+1}$, and let $\widehat L_t,\widehat L_{t+1}$ have error bounds $E_t,E_{t+1}$. Their ordering is guaranteed correct if $|\widehat L_{t+1}-\widehat L_t|>E_t+E_{t+1}$ (Appendix~\ref{app:proofs}). We measure the FP32 loss change relative to the observed evaluation error:
\begin{equation}
 r_t=\frac{|F_{\mathrm{FP32}}(x_{t+1})-F_{\mathrm{FP32}}(x_t)|}{|F_p(x_t)-F_{\mathrm{FP32}}(x_t)|}.
 \label{eq:loss-ratio}
\end{equation}
If the evaluation error at $x_{t+1}$ is no larger than at $x_t$, then $r_t>2$ guarantees the correct order; a smaller ratio means only that the bound gives no guarantee.

The two decisions thus fail at different times. As the attack converges, its steps and hence its loss changes shrink, while the evaluation error, which scales with the loss value, does not. The ratio $r_t$ therefore falls late in the search, so unreliable comparisons concentrate in the last updates. Unreliable success decisions do not concentrate, since a candidate can lie near the boundary at any iteration. If late comparisons caused the weakening, correcting only the last updates would remove it; if success decisions cause it, every update must be corrected, and correcting only the first or the last updates leaves a deficit (H1).

\subsection{Gradient errors}
\label{sec:backward}

An inexact gradient harms the attack only if it reduces the progress of a step. For an executed feasible update $d=x_{p,t+1}-x_{p,t}$ with gradient error $\|g_p-\nabla F\|_\infty\le\delta_g$ and a $\beta$-Lipschitz $\nabla F$ along the step,
\begin{equation}
 F(x+d)-F(x)\ge g_p^\top d-\delta_g\|d\|_1-\tfrac{\beta}{2}\|d\|_2^2.
 \label{eq:actual-progress}
\end{equation}
For clipped sign steps, the core of APGD's update, Lemma~\ref{lem:gradient-step} sharpens this bound: a sign error can occur only where $|\nabla F_i|\le\delta_g$, and the bound charges it only in coordinates that move; an entry that the rounded gradient leaves at zero does not move and forgoes the progress of the FP32 step instead. A gradient can therefore disagree with FP32 in many signs, for example in entries too small to matter, and still lose little progress; sign agreement alone does not show which errors matter.

Correcting the logit values does not make the gradient exact. Write each gradient as $g_q=J_q^\top v_q+\omega_q$ for $q\in\{p,\mathrm{FP32}\}$, with the network's Jacobian $J$, the derivative $v$ of the loss with respect to the logits, and the remaining arithmetic error $\omega$. Then
\begin{equation}
 \begin{aligned}g_p-g_{\mathrm{FP32}}={}&(J_p-J_{\mathrm{FP32}})^\top v_{\mathrm{FP32}}\\&+J_p^\top(v_p-v_{\mathrm{FP32}})+(\omega_p-\omega_{\mathrm{FP32}}).\end{aligned}
 \label{eq:gradient-factors}
\end{equation}
FP32 logits correct only the loss factor $v_p$. The network term and arithmetic error remain, so value correction alone cannot remove the weakening where these errors are large (H2).

\subsection{Sensitive normalizations}
\label{sec:rounding}

Most layers pass a rounding error on at about its own size; a normalization can multiply it. Under mixed precision, convolutions and matrix multiplications accumulate in FP32 and round their output once, and elementwise activations change the relative error of their input only moderately. Each of these layers thus adds an error of about $u$ to the values it passes on. Inference-time normalization $b(a)=\gamma(a-\mu)/\sigma+\tau$ is different: it rescales its input by statistics of the data, subtracting the mean $\mu$ and dividing by the spread $\sigma$. Rounding the stored input causes an error relative to $a$, $|\Delta a|\le u|a|$, but the normalized output carries the centered value $a-\mu$. Its relative error can therefore reach
\begin{equation}
 \frac{|\Delta a|}{|a-\mu|}\le u\,\kappa(a),\qquad \kappa(a)=\frac{|a|}{|a-\mu|}.
 \label{eq:kappa}
\end{equation}
If the activations entering a normalization share a common offset that is large compared with their spread, $|\mu|\gg\sigma$, then nearly every activation lies close to the mean and $\kappa\approx|\mu|/\sigma$. The subtraction cancels most of the digits that $a$ and $\mu$ share, the classical cancellation of floating-point subtraction \citep{higham2002accuracy}, and only the rounding error survives at full size. In BF16, with $u=2^{-8}\approx0.4\%$ (Table~\ref{tab:precision-formats}), an offset 100 times the spread gives an error of up to 40\% in every normalized value. If the offset is comparable to the spread, $\kappa$ is of order one and the error stays near $u$.

Two consequences follow. First, the sensitivity belongs to a few layers, not to the whole network: only normalizations whose input carries a large offset are affected, and $\kappa$ can be measured at each normalization on a few inputs. Second, correction must precede the subtraction. Running the normalization itself in FP32 cannot recover an input that has already been rounded; only the operator that produces this input, together with its stored output, can be kept in higher precision. A model whose gradient error comes from such a normalization should regain its strength once that producing operator runs in FP32, and a model whose normalizations all have small $\kappa$ should need no promotion (H3).

\subsection{Gradient underflow}
\label{sec:underflow}

FP16 offers a rival explanation that involves no decisions. Its smallest normal value is $2^{-14}$, and smaller magnitudes lose precision, and magnitudes below about $3\times10^{-8}$ ($2^{-25}$) round to zero. Input gradients of the cross-entropy loss can be that small. A zero entry has sign zero, so the attack does not move that pixel although the FP32 attack would. Multiplying the loss by a fixed factor $S$ lifts small entries back into the representable range without changing their signs in exact arithmetic; this is the idea behind loss scaling in mixed-precision training \citep{micikevicius2018mixed}. The factor cannot be increased without limit, since FP16 overflows above 65504. If underflow caused the weakening, it would affect only models with small gradients, and it would disappear once the gradient is scaled; H4 predicts that it does not.

\section{Targeted Corrections}
\label{sec:method}

\begin{algorithm*}[!t]
\caption{\VG{}-$K$ for one APGD run ($K=T+1$: \VG{}).}
\label{alg:st}
\begin{algorithmic}[1]
\Require Candidate batch $X_n$ at call $n\in\{1,\dots,T+1\}$ (call $1$: random start; call $t+1$: candidate after update $t$); models $\hat f,f$; schedule $K\in\{1,\dots,T+1\}$
\State $\hat Z\gets\hat f(X_n)$ \Comment{differentiable, low precision}
\If{$n>T+1-K$} \Comment{call lies among the last $K$ calls}
  \State $Z\gets f(X_n)$ \Comment{FP32, no gradient tracking}
  \State \Return $\hat Z+\mathrm{sg}(Z-\hat Z)$ \Comment{FP32 values, low-precision gradient}
\EndIf
\State \Return $\hat Z$ \Comment{low-precision values and gradient}
\end{algorithmic}
\end{algorithm*}

The loss-gap analysis in Section~\ref{sec:analysis} separates evaluation error from changes to the search path. We address the evaluation term by supplying FP32 decision values while retaining low-precision gradients (\VG{}), and target BF16 rounding amplification along the search path by promoting operators that feed sensitive normalizations (\OP{}). Because successes that the search finds usually persist into the last updates, where loss comparisons are also least reliable, we further restrict value correction to these updates (\VG{}-$K$) to reduce FP32 recomputation.

Both corrections operate through a model wrapper and leave the attack algorithm unchanged. Inputs, perturbations and attack state remain in FP32. Let $f$ denote the FP32 model and $\hat f$ its low-precision counterpart, with logits returned in FP32. FP32 verification of attack outputs is retained.

\subsection{Value correction (\VG{})}
\label{sec:method-loss}

\begin{figure}[!t]
\centering
\includegraphics[width=\linewidth]{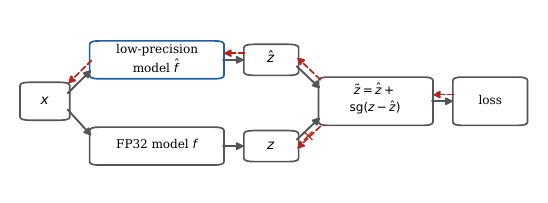}
\caption{Value correction (\VG{}). Grey: forward pass; red, dashed: backward pass; $\times$: no gradient through $z$.}
\label{fig:st}
\end{figure}

The evaluation term disappears if every value the attack uses is the FP32 value, while the gradient may stay in low precision. At each call, the wrapper therefore also runs the FP32 model without gradient tracking and returns the straight-through construction \citep{bengio2013estimating}
\begin{equation}
 \tilde z=\hat z+\mathrm{sg}(z-\hat z),
 \label{eq:st}
\end{equation}
where $z=f(x)$ and $\hat z=\hat f(x)$ are the logits $z_{\mathrm{FP32}}(x)$ and $z_p(x)$ of Section~\ref{sec:missed}. The operator $\mathrm{sg}$ is the stop-gradient: it returns its argument unchanged, $\mathrm{sg}(v)=v$, but differentiation treats its output as a constant, $\partial\,\mathrm{sg}(v)/\partial v=0$ (\texttt{detach()} in PyTorch). Hence $\tilde z=z$ in value, up to one FP32 rounding, while $\partial\tilde z/\partial x=\partial\hat z/\partial x$. Figure~\ref{fig:st} traces both passes. In the forward pass (grey), $\tilde z$ carries the FP32 value $z$, so every loss and decision inside the attack uses FP32 values. In the backward pass (red), $\mathrm{sg}$ cuts the path through $z$, so the gradient flows through $\hat f$ only and keeps its low-precision cost. The corrected logits must remain in FP32 through loss evaluation, since casting them back to low precision would round them again. The gradient is thus only partly corrected. Of its two factors in Equation~\eqref{eq:gradient-factors}, the loss factor becomes the FP32 value, converted once into the low-precision graph (Appendix~\ref{app:proofs}), while the network term is still computed in low precision. Applied at every call, this construction is the full correction, \VG{}, and costs one FP32 forward pass per call.

\subsection{Correcting only the last updates (\VG{}-$K$)}
\label{sec:method-late}

\VG{} pays an FP32 forward pass at every call, which removes most of the low-precision speedup. Most of its benefit, however, can be obtained in the last updates, because FP32 values there recover successes that earlier rounded decisions missed. APGD stores the latest candidate it judges adversarial and returns it at the end of the run. Because the attack keeps increasing the loss, a candidate that has crossed the decision boundary usually stays across it in the following updates. An image that the search broke earlier is therefore usually still broken in the last updates, where an FP32 decision recognizes the success and stores it. A confirmed success found there also replaces an earlier false one. What a late correction can miss is a success that the search finds and loses again before the last updates.

FP32 values in the last updates also correct the loss comparisons, which become least reliable as the attack converges.

\VG{}-$K$ follows from these two observations. It applies Equation~\eqref{eq:st} only to the calls of the last $K$ of the $T=100$ updates and leaves the earlier calls in low precision, so that $K$ of the $T+1$ calls of a run pay the FP32 forward pass (Algorithm~\ref{alg:st}); \VG{} corrects all $T+1$ calls, including the random start. The call count restarts at every run of APGD-CE and of APGD-T. In the corrected calls, the values are FP32 and the loss factor of the gradient is the converted FP32 value, while the network part of the gradient stays in low precision, as in \VG{}.

\VG{}-$K$ cannot recover a success that the search visits only before the corrected window and then leaves, nor undo changes to the search path made by earlier rounded decisions. It therefore trades a small deficit in attack strength for speed; by H1, only correcting every update, as \VG{} does, removes this deficit.

\subsection{Operator promotion (\OP{})}
\label{sec:method-operators}

\begin{figure}[!t]
\centering
\includegraphics[width=\linewidth]{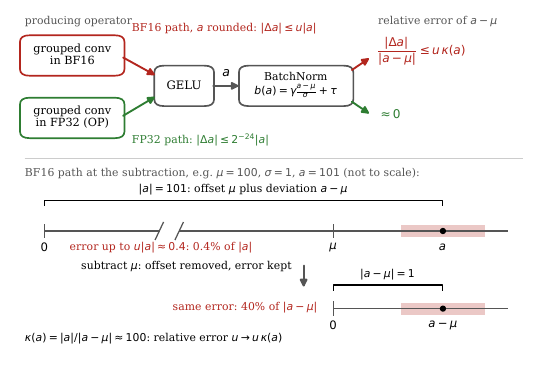}
\caption{Operator promotion (\OP{}) in BF16. Top: the two producing operators and the relative error of $a-\mu$ they cause. Bottom: subtracting $\mu$ removes the offset of $a$ but keeps its rounding error.}
\label{fig:dw}
\end{figure}

\VG{} and \VG{}-$K$ leave the network term of the gradient in low precision. This suffices for most models, but in BF16 a few normalizations amplify the rounding of their input enough to misdirect the search. A normalization $b(a)=\gamma(a-\mu)/\sigma+\tau$ uses only the deviation $a-\mu$ of its input from the mean. When its inputs share a large offset, rounding $a$ to BF16 leaves a relative error of up to $u\,\kappa(a)$ in this deviation (Equation~\eqref{eq:kappa}): for $\mu=100$, $\sigma=1$ and $a=101$, an error of up to $0.4$ in a deviation of $1$, or 40\% (Figure~\ref{fig:dw}, bottom). The low-precision backward pass reuses these activations, so later layers' Jacobians are evaluated at corrupted values and the gradient that reaches the input is corrupted even when every value the attack sees is correct (H2). Running the normalization itself in FP32 does not help, because its input has already been rounded. \OP{} instead runs the operator that produces this input in FP32 and keeps its output in FP32, so the deviation is accurate (Figure~\ref{fig:dw}, top).

Finding the operators to promote requires no attack. One forward pass on a few inputs gives $\kappa$ at every normalization of a model. A normalization with small $\kappa$ keeps the BF16 error near $u$ and needs nothing; the producer of a normalization with large $\kappa$ is promoted. Among the models we evaluate, this measurement singles out one operator type: the grouped convolution in the local patch-interaction block of XCiT-S12, which feeds a BatchNorm through a GELU (Section~\ref{sec:ablations}). \OP{} therefore runs every grouped convolution (\texttt{groups>1}) in FP32 inside autocast. The GELU then receives an FP32 input and computes in FP32 as well, since autocast leaves elementwise operations in the precision of their input. The rule needs no per-layer choice, and grouped convolutions perform only a small share of a model's arithmetic. For another architecture, the same measurement may select a different operator. \OP{} modifies the model that \VG{} or \VG{}-$K$ calls and is not used on its own.

\subsection{Cost}
\label{sec:method-cost}

Let $s_0$ be the speedup of the uncorrected low-precision attack, that is, the FP32 attack time divided by its time; let $c$ be the cost of one FP32 forward pass in units of one FP32 attack iteration; and let $\phi$ be the share of calls that are corrected ($\phi=K/(T+1)$ for \VG{}-$K$ and $\phi=1$ for \VG{}). Adding the FP32 forward passes to the time of the uncorrected attack gives the speedup of a correction:
\begin{equation}
 s\approx(1/s_0+c\,\phi)^{-1}\le s_0.
 \label{eq:cost}
\end{equation}
A correction only adds work, so it never exceeds the uncorrected speedup. \VG{} has $\phi=1$ and is slower than the FP32 attack whenever $c>1-1/s_0$. The retained speedup therefore depends on three levers: the uncorrected speedup $s_0$, which is larger on GPUs whose low-precision throughput far exceeds their FP32 throughput; the cost $c$ of the FP32 forward pass; and the corrected share $\phi$, which \VG{}-$K$ reduces at a small price in attack strength. \OP{} adds the cost of running the grouped convolutions in FP32. Section~\ref{sec:rq2} reports measurements of all these costs.

\section{Evaluation}
\label{sec:evaluation}
\label{sec:experiments}

Our evaluation addresses four questions. \textbf{RQ1}: does the corrected attack preserve the FP32 attack's success? \textbf{RQ2}: what does it cost? \textbf{RQ3}: which computations must be corrected (H1--H4)? \textbf{RQ4}: how far do the results carry to ImageNet, and where do they fail?

\subsection{Setup}
\label{sec:experimental-settings}

The models (Table~\ref{tab:model-ids}, Appendix~\ref{app:models}) are $\ell_\infty$ entries of RobustBench \citep{croce2021robustbench}, whose pre-trained weights we load from RobustBench by the listed identifiers. Eleven of them carry the attack-strength and timing results: on CIFAR-10 and CIFAR-100, ResNet-18 \citep{addepalli2022efficient}, WRN-34-10 \citep{chen2021ltd} and the vision transformer XCiT-S12 \citep{debenedetti2023light}, and on CIFAR-10 also ResNet-50 \citep{engstrom2019robustness}; on ImageNet, ResNet-18, ResNet-50 and WRN-50-2 \citep{salman2020adversarially} and Swin-L \citep{xu2026mimir}. PreAct ResNet-18 \citep{rade2022reducing} and ConvNeXt-T \citep{singh2023revisiting} appear only in the pilot diagnostics of Section~\ref{sec:ablations}.

We follow the standard evaluation of RobustBench and AutoAttack \citep{croce2020autoattack}: $\epsilon=8/255$ on CIFAR and $4/255$ on ImageNet, the full 10{,}000-image CIFAR test sets and RobustBench's 5{,}000-image ImageNet subset, and AutoAttack's configuration of its gradient-based attacks: APGD-CE with one restart, then APGD-T with nine target classes, each with 100 updates and each on the images still classified correctly. We omit AutoAttack's last two attacks, FAB-T and Square, because they find almost no further successes on these models. In FP32, APGD-CE and APGD-T alone reproduce RobustBench's AutoAttack robust accuracy within 0.07 points on ten of the eleven models, and on the ImageNet ResNet-50 they report 0.28 points less (Tables~\ref{tab:model-ids} and~\ref{tab:native}).

The reference runs the same attack in FP32, with TF32 disabled and deterministic cuDNN; low-precision attacks use PyTorch autocast (FP16, BF16) or TF32 matrix multiplications. Every run attacks the full test set and is compared with an FP32 run of the same model and batch size. We compare the uncorrected attack, Native, with \VG{}, \VG{}-$K$ and \OP{} (Section~\ref{sec:method}), which keep the FP32 check of the returned inputs (Section~\ref{sec:verification}); \OP{} applies only to XCiT-S12, the only one of the eleven models with grouped convolutions, and is used in BF16. As a second FP32 reference, we run the attack with MIFPE's loss (Section~\ref{sec:rq1}). Configurations that deviate from this setup are described with the experiment that uses them.

The tables report the difference $\Delta$ of Section~\ref{sec:missed}, averaged over runs: the number of extra robust images that a method reports on the test set compared with its paired FP32 run. Two FP32 runs with different seeds also differ, because the attack starts from random points: on the seven CIFAR models, their robust counts differ by a median of \SeedNetMedian{} and at most \SeedNetMax{} images (\SeedNetPairs{} pairs; first row of Table~\ref{tab:main}). We summarize the uncertainty of $\Delta$ with the 95\% interval $(\sum|\mathcal M|-\sum|\mathcal G|\pm1.96\sqrt{\sum|\mathcal M|+\sum|\mathcal G|})/\text{runs}$. It is approximate: it treats the missed and gained images as independent, although repeated runs reuse the same test images, so it is narrower than an exact interval when a method has several runs per model. A method is \emph{systematically weaker} when this interval lies above zero, that is, when its deficit repeats across runs, even if it is smaller than the seed variation. A method \emph{matches FP32} when the interval contains zero and $\Delta$ stays within the seed variation; this is a practical criterion, not a formal equivalence test. We also report the exact two-sided sign test of the pooled missed and gained counts. \emph{FP32 calls} is the share of image-calls inside APGD whose values are recomputed in FP32. \emph{Speedup} is the FP32 attack time divided by the method's time, on the same GPU and batch; all timings use the NVIDIA RTX 5090.

\subsection{RQ1: Attack strength}
\label{sec:rq1}

Table~\ref{tab:main} asks whether a low-precision attack can stand in for the FP32 attack. It pools all runs of each method and format on the seven CIFAR model--dataset pairs (upper block) and the four ImageNet models (lower block); a positive $\Delta$ means a weaker attack. The FP32 rows set the yardstick: two FP32 runs with different seeds differ by a median of \SeedNetMedian{} images, so a deficit of that size is within the noise of the reference itself. Measured against it, the uncorrected attack cannot stand in for FP32. Native overstates robustness by \DeltaFpNone{} images per run in FP16 and \DeltaBfNone{} in BF16 on the CIFAR models, more than ten and sixty times the seed variation, and checking its returned inputs in FP32 does not remove this deficit (Section~\ref{sec:verification}). TF32 is the exception: with that check it already matches FP32 ($\Delta=\DeltaTfCheck{}$ on CIFAR) and needs no correction.

\begin{table}[tb]
\centering\small\setlength{\tabcolsep}{3pt}
\begin{tabular}{@{}llrr@{}}
\toprule
Format & Method & $\Delta$ & 95\% interval \\
\midrule
\multicolumn{4}{@{}l}{\emph{CIFAR-10 and CIFAR-100}} \\
FP32 & another seed & $\pm\SeedNetMedian{}$ & $\pm\SeedNetMax{}$ (max) \\
 & MIFPE loss & $-2.1$ & $[-3.8, -0.5]$ \\
\midrule
TF32 & Native & $+3.4$ & $[+1.9, +5.0]$ \\
\midrule
FP16 & Native & $+22.6$ & $[+19.9, +25.3]$ \\
 & \VG{}-20 & $+1.7$ & $[+0.7, +2.6]$ \\
 & \VG{}-40 & $+1.2$ & $[+0.2, +2.1]$ \\
 & \VG{} & $+0.6$ & $[-0.4, +1.5]$ \\
\midrule
BF16 & Native & $+128.7$ & $[+121.2, +136.1]$ \\
 & \VG{}-20 + \OP{} & $+7.1$ & $[+5.0, +9.2]$ \\
 & \VG{}-40 + \OP{} & $+4.1$ & $[+2.4, +5.8]$ \\
 & \VG{} (without \OP{}) & $+7.8$ & $[+5.4, +10.1]$ \\
 & \VG{} + \OP{} & $+0.1$ & $[-1.4, +1.7]$ \\
\midrule
\multicolumn{4}{@{}l}{\emph{ImageNet}} \\
\midrule
FP32 & MIFPE loss & $+0.8$ & $[-1.0, +2.5]$ \\
\midrule
TF32 & Native & $+1.0$ & $[-0.4, +2.4]$ \\
\midrule
FP16 & Native & $+9.2$ & $[+6.3, +12.2]$ \\
 & \VG{}-20 & $+3.0$ & $[+1.3, +4.7]$ \\
 & \VG{} & $+0.6$ & $[-0.4, +1.6]$ \\
\midrule
BF16 & Native & $+47.8$ & $[+41.0, +54.5]$ \\
 & \VG{}-20 & $+12.2$ & $[+8.8, +15.7]$ \\
 & \VG{} & $+1.0$ & $[-0.2, +2.2]$ \\
\bottomrule
\end{tabular}

\caption{Attack strength against the FP32 attack.}
\label{tab:main}
\label{tab:family-results}
\end{table}

\VG{}-20 closes almost all of this gap while correcting one call in five, which makes it a practical substitute for the FP32 attack. In FP16 on the CIFAR models it reports $\Delta=\DeltaFpLateTwenty{}$, within the seed variation and about a thirteenth of Native's deficit. In BF16 with \OP{}, \VG{}-20 and \VG{}-40 reduce Native's \DeltaBfNone{} to \DeltaBfLateTwenty{} and \DeltaBfLateForty{}, and on ImageNet \VG{}-20 reduces it from $\InDeltaNoneFp{}$ to $\InDeltaLateFp{}$ in FP16 and from $\InDeltaNoneBf{}$ to $\InDeltaLateBf{}$ in BF16. For an evaluator, what remains is a change of 0.02 percentage points of robust accuracy in FP16 on the CIFAR models and at most 0.24 points in any pooled setting (ImageNet, BF16). Because the small deficit recurs in most runs, its interval on the CIFAR models in FP16, $\LateInterval{}$, lies above zero; we therefore report \VG{}-20 as slightly weaker than FP32 rather than equivalent to it, whereas the weakening of Native is large and unambiguous.

The reference that \VG{}-20 approaches is itself a strong attack. Replacing its loss by the alternative objective of MIFPE \citep{yu2023efficient}, which computes the loss from rescaled logits to make the attack stronger, changes it by about the seed variation. We ran it once per model in FP32 with its default scale inside the same APGD, paired with the standard FP32 attack on the same GPU and batch (MIFPE loss in Table~\ref{tab:main}): it finds 2.1 more successes per run on the CIFAR models (interval $[-3.8,-0.5]$, sign test $p=0.02$; 7 of the 15 net successes on XCiT-S12 for CIFAR-100, at most 3 on each other model) and 0.8 fewer on ImageNet (interval $[-1.0,+2.5]$). A different objective thus buys little strength over the standard one that our corrections keep, and it leaves the cost unchanged (within 1\% on two CIFAR models), whereas \VG{}-20 runs the standard attack \LateSpeedFp{}$\times$ faster than FP32 in FP16 on the CIFAR models (Section~\ref{sec:rq2}).

The full correction, \VG{}, shows that the remaining deficit comes from the schedule and not from the low-precision gradient, as the analysis predicts. With FP32 values at every call and the gradient still in 16 bits, \VG{} matches FP32: in FP16 on the CIFAR models it reports $\Delta=\DeltaFpVG{}$ with an interval $\VGFpInterval{}$ that contains zero (\VGFpMissed{} missed and \VGFpGained{} gained over \VGFpRuns{} runs, sign test $p=\VGFpP{}$), in BF16 with \OP{} $\Delta=\DeltaBfVG{}$ (interval $\VGBfInterval{}$), and on ImageNet in FP16 $\Delta=\InDeltaVGFp{}$ (interval $\InVGFpInterval{}$). The exceptions point to the mechanisms that correct values cannot reach. Without \OP{}, XCiT-S12 in BF16 misses \PromAllWithoutMissed{} FP32 successes and gains \PromAllWithoutGained{}, which lifts $\Delta$ over the seven CIFAR pairs to \DeltaBfVGNoOp{} (Section~\ref{sec:ablations}); on ImageNet in BF16 the interval of \VG{} contains zero ($\Delta=\InDeltaVGBf{}$, interval $\InVGBfInterval{}$), but its misses concentrate on two ResNets (Section~\ref{sec:generality}). Since \VG{} saves no time (Section~\ref{sec:rq2}), it serves to confirm the analysis, and \VG{}-20 is the setting we recommend.

\subsection{RQ2: Cost}
\label{sec:rq2}
\label{sec:model-timing}

\begin{table*}[t]
\centering\small
\begin{tabular}{@{}llrrrrrrr@{}}
\toprule
 & & TF32 & \multicolumn{3}{c}{FP16} & \multicolumn{3}{c}{BF16} \\
\cmidrule(lr){3-3}\cmidrule(lr){4-6}\cmidrule(l){7-9}
Model & Data & Native & Native & \VG{} & \VG{}-20 & Native & \VG{} & \VG{}-20 \\
\midrule
WRN-34-10~\cite{chen2021ltd} & CIFAR-10  & 0.98 & 1.88 & 1.00 & 1.58 & 1.95 & 1.01 & 1.63 \\
ResNet-18~\cite{addepalli2022efficient} & CIFAR-10  & 1.38 & 2.51 & 1.10 & 1.97 & 2.64 & 1.12 & 2.04 \\
ResNet-50~\cite{engstrom2019robustness} & CIFAR-10  & 1.18 & 1.98 & 1.14 & 1.69 & 2.10 & 1.16 & 1.77 \\
XCiT-S12~\cite{debenedetti2023light} & CIFAR-10  & 1.32 & 1.71 & 0.99 & 1.50 & 1.77 & 0.99 & 1.48 \\
WRN-34-10~\cite{chen2021ltd} & CIFAR-100 & 0.91 & 1.74 & 0.95 & 1.49 & 1.79 & 0.97 & 1.52 \\
ResNet-18~\cite{addepalli2022efficient} & CIFAR-100 & 1.34 & 2.42 & 1.07 & 1.90 & 2.56 & 1.10 & 2.00 \\
XCiT-S12~\cite{debenedetti2023light} & CIFAR-100 & 1.24 & 1.63 & 0.97 & 1.43 & 1.67 & 0.96 & 1.38 \\
Swin-L~\cite{xu2026mimir} & ImageNet  & 1.50 & 2.04 & 1.25 & 1.95 & 2.05 & 1.25 & 1.94 \\
ResNet-18~\cite{salman2020adversarially} & ImageNet  & 1.13 & 1.86 & 1.08 & 1.60 & 1.80 & 1.07 & 1.63 \\
ResNet-50~\cite{salman2020adversarially} & ImageNet  & 1.16 & 1.93 & 1.12 & 1.68 & 1.94 & 1.12 & 1.67 \\
WRN-50-2~\cite{salman2020adversarially} & ImageNet  & 1.28 & 2.32 & 1.17 & 1.95 & 2.37 & 1.17 & 1.98 \\
\bottomrule
\end{tabular}

\caption{Speedup over the FP32 attack on an NVIDIA RTX 5090.}
\label{tab:model-timing}
\label{tab:elapsed}
\end{table*}

A correction is useful only if it keeps the speed that motivates low precision. \VG{}-20 does: it keeps 78--96\% of the uncorrected speedup $s_0$ in FP16 and 77--95\% in BF16 on every model (Table~\ref{tab:model-timing}), and runs \LateSpeedFp{}$\times$ faster than FP32 in FP16, against \NativeSpeedFp{}$\times$ for the uncorrected attack. This is close to the ceiling of Equation~\eqref{eq:cost}, because correcting 20 of the 101 calls adds only a fifth of an FP32 forward pass per update. \VG{} pays that pass at every call and runs at \VGSpeedFp{}$\times$ the FP32 speed: about as fast as FP32 on the CIFAR models (0.95--1.14$\times$ in FP16) and slightly faster on the four ImageNet models (1.08--1.25$\times$), where the FP32 forward pass costs less relative to an attack iteration. Both speeds fit the cost model with $c\approx0.4$--$0.5$ on every CIFAR model, so Equation~\eqref{eq:cost} predicts the speed of other schedules and can be used to choose $K$ for a target speed. In BF16, \VG{}-20 and \VG{} on XCiT-S12 include \OP{}.

The size of the speedup depends on the GPU. FP16 and BF16 halve the memory traffic of FP32 \citep{nvidia2023gpu}, and on data-center GPUs their peak tensor-core throughput is twice that of TF32 \citep{nvidia2020a100,nvidia2022h100}. Our speedups were measured on one consumer GPU model, whose TF32 tensor-core throughput is close to its FP32 throughput, so TF32 gains little here (\NativeSpeedTf{}$\times$ for Native); speedups on other GPUs were not measured. The two settings that remain thus serve different needs. Where a result must match FP32, the TF32 attack with an FP32 check of its returned inputs is the simplest choice: it matches FP32 (Section~\ref{sec:rq1}) and runs at 0.92--1.64$\times$ here, faster than \VG{} on eight of the ten models with a matched timing. Where a deficit of about the seed variation is acceptable, \VG{}-20 is faster than TF32 on every model.

\subsection{RQ3: Which computations must be corrected?}
\label{sec:ablations}

\begin{table*}[t]
\centering\small
\begin{tabular}{@{}llrrrrr@{}}
\toprule
Question & Method & $\Delta$ & 95\% interval & $|\mathcal M|/|\mathcal G|$ & Sign $p$ & FP32 calls \\
\midrule
Which calls? & \VG{}-F20 (first 20 updates; 2 runs) & $+20.0$ & $[+13.1, +26.9]$ & 45/5 & $4{\times}10^{-9}$ & 20\% \\
 & \VG{}-10 & $+3.6$ & $[+1.7, +5.4]$ & 35/10 & $2{\times}10^{-4}$ & 10\% \\
 & \VG{}-20 & $+1.7$ & $[+0.7, +2.6]$ & 78/40 & $6{\times}10^{-4}$ & 20\% \\
 & \VG{}-40 & $+1.2$ & $[+0.2, +2.1]$ & 72/46 & 0.02 & 40\% \\
 & \VG{}-60 & $+1.1$ & $[-0.5, +2.8]$ & 22/14 & 0.24 & 60\% \\
 & \VG{}-80 & $+1.7$ & $[+0.3, +3.1]$ & 19/7 & 0.03 & 80\% \\
 & \VG{} (all calls) & $+0.6$ & $[-0.4, +1.5]$ & 27/19 & 0.30 & 100\% \\
\midrule
BF16, XCiT-S12 (2 runs) & \VG{}, without \OP{} & $+29.5$ & $[+21.7, +37.3]$ & 61/2 & $4{\times}10^{-16}$ & 100\% \\
 & \VG{} + \OP{} & $-1.0$ & $[-4.4, +2.4]$ & 5/7 & 0.77 & 100\% \\
 & \VG{}-20, without \OP{} & $+57.5$ & $[+46.8, +68.2]$ & 117/2 & $2{\times}10^{-32}$ & 20\% \\
 & \VG{}-20 + \OP{} & $+3.5$ & $[-0.8, +7.8]$ & 13/6 & 0.17 & 20\% \\
 & \VG{}-40, without \OP{} & $+52.5$ & $[+42.3, +62.7]$ & 107/2 & $2{\times}10^{-29}$ & 40\% \\
 & \VG{}-40 + \OP{} & $+1.0$ & $[-2.9, +4.9]$ & 9/7 & 0.80 & 40\% \\
\bottomrule
\end{tabular}

\caption{Which calls need FP32 values, and what \OP{} adds.}
\label{tab:ablation}
\end{table*}

RQ1 shows that FP32 values in the last updates recover most of the attack's strength; RQ3 tests why, one hypothesis of Section~\ref{sec:analysis} at a time. Table~\ref{tab:ablation} varies the calls and operators that use FP32. The upper block applies \VG{} in FP16 on the CIFAR models in the first 20 updates (\VG{}-F20), in the last $K$ updates (\VG{}-$K$), or at every call; the lower block runs \VG{}, \VG{}-20 and \VG{}-40 in BF16 on the two XCiT-S12 models, without and with \OP{}. Besides $\Delta$ and its interval, the table gives the missed and gained successes summed over runs, the sign test, and the share of calls computed in FP32, which sets the cost of each schedule (Equation~\eqref{eq:cost}).

\begin{table}[!t]
\centering\footnotesize\setlength{\tabcolsep}{3pt}
\begin{tabular}{@{}lrrrrr@{}}
\toprule
 & \multicolumn{3}{c}{PreAct ResNet-18} & \multicolumn{2}{c}{XCiT-S12} \\
\cmidrule(lr){2-4}\cmidrule(l){5-6}
Updates & TF32 & FP16 & BF16 & FP16 & BF16 \\
\midrule
1--20 & 78.78 & 28.71 & 3.66 & 1.29 & 0.15 \\
21--40 & 23.87 & 8.62 & 1.14 & 0.24 & 0.04 \\
41--60 & 9.35 & 3.28 & 0.44 & 0.08 & 0.02 \\
61--80 & 2.26 & 0.82 & 0.11 & 0.02 & 0.01 \\
81--90 & 0.56 & 0.21 & 0.03 & 0.00 & 0.00 \\
91--100 & 0.16 & 0.06 & 0.01 & 0.00 & 0.00 \\
\midrule
Error & $6.4\mathrm{e}{-5}$ & $1.8\mathrm{e}{-4}$ & $1.3\mathrm{e}{-3}$ & $2.3\mathrm{e}{-3}$ & $2.2\mathrm{e}{-2}$ \\
$k^\star$ & 79 & 68 & 33 & 14 & $<11$ \\
\bottomrule
\end{tabular}

\caption{Loss ratio $r_t$ per block of updates on CIFAR-100. Error: median evaluation error of the loss; $k^\star$: update at which $r_t$ falls below one ($<11$: before update 11).}
\label{tab:loss-ratio}
\end{table}

H1 predicts that the two decisions fail at different times: loss comparisons become unreliable only as the attack converges, whereas a success decision can err at any update. Table~\ref{tab:loss-ratio} tests the first half. It gives the loss ratio $r_t$ of Equation~\eqref{eq:loss-ratio}, the median FP32 loss change between updates divided by the median evaluation error of the loss, on CIFAR-100 for PreAct ResNet-18 and XCiT-S12. A comparison is guaranteed correct when $r_t>2$; below one, the loss change is smaller than the error itself. As a ratio of medians, the table describes each update as a whole and guarantees no single comparison.

The ratio behaves as predicted. It falls by more than two orders of magnitude over the run in every column, because the loss changes shrink as the attack converges while the evaluation error does not, and it falls earlier where the error is larger: on PreAct ResNet-18 the crossover $k^\star$ moves from update \TraceTfCross{} in TF32 to \TraceFpCross{} in FP16 and \TraceBfCross{} in BF16, whose unit roundoff is eight times that of FP16, and on XCiT-S12, whose error is larger still, comparisons are unreliable over most of the run, from update 14 in FP16 and from the first block in BF16. Unreliable comparisons alone, however, cannot explain the weakening: in TF32 the ratio also falls below one in the last updates, yet the TF32 attack with an FP32 check misses about as many successes as it gains (Table~\ref{tab:pilot}). The weakening therefore points mainly to rounded success decisions.

The schedule ablation supports this account and explains the choice of $K$. Correcting the first 20 updates, which we ran on the two XCiT-S12 models, leaves the attack far weaker (\FirstTwentyMissed{} missed, \FirstTwentyGained{} gained): it fixes the comparisons where they are still reliable and leaves every later success decision in low precision. Correcting the last $K$ updates instead leaves only $\Delta=\DeltaFpStTen{}$ at $K=10$, \DeltaFpLateTwenty{} at $K=20$ and \DeltaFpStSixty{} at $K=60$, because successes found earlier persist into the corrected window, where FP32 decisions store them (Section~\ref{sec:method-late}). Only correcting every update removes the deficit entirely (interval around zero over 14 runs); \VG{}-60 and \VG{}-80 rest on 7 runs each, and \VG{}-80 does not continue the trend. Since the cost grows linearly with $K$ while the gain beyond $K=20$ is within the seed variation, $K=20$ is the cheapest schedule that brings the attack within that variation in FP16.

H2 and H3 explain the one model on which correct values are not enough. Pilot measurements, on 250 images per model at a random point of the $\epsilon$-ball, find a single sensitive normalization among the evaluated models: the BatchNorm of XCiT-S12's local patch-interaction block, fed by a grouped convolution through a GELU, has a median $\kappa$ above 100, against at most 5.3 at the most sensitive normalization of every other model we measured (ResNet-18 and WRN-34-10 on CIFAR-10, ResNet-18 on ImageNet, and the pilot models PreAct ResNet-18 and ConvNeXt-T). As H2 predicts, this normalization weakens the BF16 attack even when every value is correct: \VG{} on XCiT-S12 misses \PromAllWithoutMissed{} FP32 successes and gains \PromAllWithoutGained{}. As H3 predicts, promoting the one operator that feeds it repairs both the gradient and the attack: BF16 gradient-sign agreement on CIFAR-100 rises from \XcitBfAgreement{}\% to \XcitBfRepairAgreement{}\% (similarly on CIFAR-10), \VG{} then misses \PromAllWithMissed{} and gains \PromAllWithGained{}, and \VG{}-20 improves from \PromLateWithoutMissed{} missed against \PromLateWithoutGained{} gained to \PromLateWithMissed{} against \PromLateWithGained{}. With $\kappa\le5.3$, the BF16 error of every other measured normalization stays within about 2\%, and \VG{} alone already leaves the other CIFAR models near balance in BF16. One forward pass that measures $\kappa$ therefore suffices to decide where \OP{} is needed.

\begin{table}[tb]
\centering\scriptsize\setlength{\tabcolsep}{3pt}
\begin{tabular}{@{}llrrr@{}}
\toprule
Model & Run & Zero grad. & Robust & Missed/gained \\
\midrule
ResNet-50 & FP32 & 0 & 1732 & -- \\
 & FP16 & 0.205 & 1749 & 17/0 \\
 & FP16, $S=64$ & 0.041 & 1748 & 16/0 \\
\midrule
WRN-50-2 & FP32 & 0 & 1906 & -- \\
 & FP16 & 0.130 & 1909 & 3/0 \\
 & FP16, $S=16$ & 0.051 & 1909 & 3/0 \\
\bottomrule
\end{tabular}

\caption{Native FP16 attack with and without a gradient scale $S$.}
\label{tab:gradscale}
\end{table}

\begin{figure}[!t]
\centering
\includegraphics[width=\linewidth]{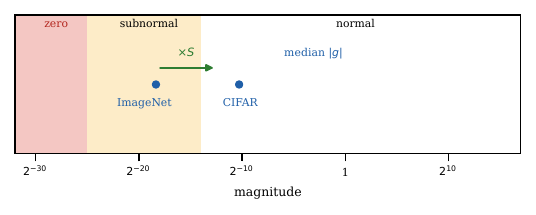}
\caption{FP16 range and median input-gradient magnitude.}
\label{fig:gradscale}
\end{figure}

H4 rules out a rival explanation: if FP16 underflow caused the weakening, scaling the gradient would remove it. Underflow is plausible on ImageNet, whose input gradients are small: on the first 200 test images their median magnitude is about $3\times10^{-6}$, against $8\times10^{-4}$ on CIFAR, inside the FP16 subnormal range (Figure~\ref{fig:gradscale}), and in FP16 up to a fifth of their entries are exactly zero. We ran the Native FP16 attack with a fixed scale $S$ chosen per model from its gradient range, $S=\GSINsixScale$ for the ImageNet ResNet-50 and $S=\GSINsevenScale$ for WRN-50-2; the CIFAR models and Swin-L need $S\le8$. Table~\ref{tab:gradscale} gives, per model and setting, the share of exactly-zero input-gradient entries at the clean images, the FP32-verified robust count, and the missed and gained FP32 successes. The scale removes most zero entries on ResNet-50 (from \GSINsixFpsixteenZero{} to \GSINsixScaledZero{}) yet leaves the attack as weak as before: the robust count barely moves (\GSINsixFpsixteenRobust{} against \GSINsixScaledRobust{}; FP32: \GSINsixFpthirtytwoRobust{}), and FP16 still misses \GSINsixScaledMissed{} FP32 successes, against \GSINsixFpsixteenMissed{} without the scale. WRN-50-2 behaves the same. On these two models, underflow is therefore not the main cause, consistent with the account in terms of decision values that the corrections target. These results come from single runs of the Native attack with an earlier version of our code.

\subsection{RQ4: Generality and failure cases}
\label{sec:generality}

The conclusions carry over to ImageNet (lower block of Table~\ref{tab:main}), whose models differ in input size and include a transformer: Native is weaker than FP32 on every model, by $\ScopeNativeFp{}$ (FP16) and $\ScopeNativeBf{}$ (BF16) images per run.

The one remaining weakness is BF16 on two ImageNet ResNets. All \InVGBfMissed{} successes that \VG{} misses there fall on \ScopeFailBf{}, which gain none. With \InVGBfMissed{} missed and \InVGBfGained{} gained successes over all ImageNet runs (sign test $p=\InVGBfP{}$), the pooled interval contains zero, but on these two models the misses all go one way (sign test $p=0.016$), a small but real shortfall. Section~\ref{sec:rounding} explains why \OP{} cannot help. We measured $\kappa$ on ResNet-18, which has no normalization with large $\kappa$ (at most 5.1); ResNet-50 was not measured. Yet in BF16 their gradient agrees with FP32 on only \GradientBfAgreement{}\% of the signs of ResNet-18. Their error thus appears spread over many layers rather than concentrated where one operator could be promoted. This is consistent with H2 without a sensitive normalization, and it marks the limit of targeted correction: removing it would require running most of the network in FP32.

\section{Discussion}
\label{sec:discussion}

\subsection{Prior work and checks against overestimation}
\label{sec:prior-response}
\label{sec:family-choice}

\emph{Gradient precision.} Limited gradient precision has been identified as a cause of overestimated robustness in half-precision evaluation \citep{andriushchenko2020understanding}. Our results refine this: the overestimate survives FP32 verification, and it comes mainly from the values behind the attack's decisions. With these values in FP32, a 16-bit gradient suffices: \VG{} keeps the gradient in FP16 or BF16, yet its interval contains zero ($\Delta=\DeltaFpVG{}$ in FP16 and $\DeltaBfVG{}$ in BF16 with \OP{} on the CIFAR models, within the variation between FP32 seeds; $\InDeltaVGFp{}$ in FP16 on ImageNet). Gradient precision still matters where rounding is amplified, before a sensitive normalization in BF16 (\OP{}) and on two ImageNet ResNets in BF16.

\emph{Loss choice.} Summing per-image losses \citep{redgrave2023batch}, as APGD does, does not prevent this weakening. Alternative objective functions \citep{gupta2022improved,yu2023efficient,yu2025relative} serve a different goal: they change the loss to make the attack stronger, not faster. With MIFPE's loss, the FP32 attack finds about two more successes per run on the CIFAR models and none more on ImageNet (Section~\ref{sec:rq1}); this small difference belongs to the objective, which our corrections keep. Our corrections change only the arithmetic, so their results compare directly with standard FP32 evaluations, and they complement methods that speed up evaluation by changing the search.

\emph{Checks against overestimation.} Three checks keep a low-precision evaluation from overstating robustness. First, compare outcomes image by image: the deficit of \VG{}-20 is small in each run but positive in most runs, so it shows only when missed and gained successes are counted against an FP32 run and pooled; report both counts with an interval rather than robust accuracy alone. Second, in BF16, measure $\kappa$ at every normalization on a few inputs and promote the operator that feeds any normalization with large $\kappa$ (Section~\ref{sec:method-operators}); if none stands out but the attack still misses successes, as on two ImageNet ResNets (Section~\ref{sec:generality}), compare against the FP32 attack on the target model. Third, attacks with longer schedules or more loss comparisons should monitor $r_t$ (Section~\ref{sec:decisions}) and compare in FP32 once it falls below two. Where a result must match the FP32 attack, run the FP32 attack or, on GPUs with TF32, the TF32 attack with FP32 verification.

\subsection{Limitations}
\label{sec:limitations}
\label{sec:controls}

Lemma~\ref{prop:bias} and Proposition~\ref{prop:asr-bridge} of Appendix~\ref{app:proofs}, which links the local guarantees to attack success, are conditional: they assume fixed search paths or valid error bounds, which APGD does not guarantee. They explain the mechanisms and motivate the corrections, while the paired outcomes provide the evidence for attack strength. The corrections are also tied to the attack: they apply wherever an attack classifies and compares candidates, but each attack's schedule and stored state must be mapped before \VG{}-$K$ can be used. \VG{} supplies FP32 values to success decisions, loss comparisons and the loss factor of the gradient at once, and our ablations vary when, not which, values are corrected. \OP{} is demonstrated on one sensitive architecture, XCiT-S12. The MIFPE reference uses one run per model, with MIFPE's loss inside APGD rather than its own PGD variant. Finally, the interval for $\Delta$ is approximate: it treats the paired images as independent across repeated runs, and an interval that contains zero shows only that no deficit is detected at this sample size. Equivalence with FP32 within a stated margin would need a dedicated test.



\section{Conclusion}
\label{sec:conclusion}

Low-precision arithmetic speeds up adversarial attacks but weakens them even when the returned inputs are verified in FP32. Our loss-gap analysis identifies rounding in the values used for attack decisions as the main cause and shows how sensitive normalization layers amplify input rounding in BF16. Using FP32 decision values in the final updates while retaining 16-bit gradients yields nearly the speed of the native low-precision attack and essentially preserves the FP32 attack success rate. The results from correcting every update confirm the analysis. Strong robustness evaluations can thus be made cheaper, provided that the attack's decisions see FP32 values and its outcome is compared image by image with the FP32 attack.

\section*{Ethical Considerations}

This work studies how reduced-precision arithmetic changes the reliability of white-box robustness evaluation. It uses publicly released RobustBench classifiers and public benchmark datasets, involves no human subjects or personal data, and attacks no deployed system. Adversarial attacks are the standard instrument for \emph{measuring} robustness; the corrections studied here make such measurements cheaper and more reliable, and a faster attack does not by itself enable attacks that the FP32 attack could not already carry out. The same speed-up could in principle lower the cost of attacking a model whose weights are available, but the paper builds on, and reports against, an existing public attack suite. We have no vulnerability in a deployed product to disclose. The main risk we see is the opposite one: an under-powered low-precision evaluation that overstates robustness, which the paired reference-verified comparison is designed to expose.

\label{paper:body-end}
\bibliographystyle{IEEEtran}
\bibliography{references}

\appendices
\section{Proofs}
\label{app:proofs}
\label{app:search}
\label{app:decisions}
\label{app:operators}
\label{app:allocation}

This appendix proves the statements of Section~\ref{sec:analysis} in its order: the decision bounds and Lemma~\ref{prop:bias} (Section~\ref{sec:decisions}), the progress bound and the gradient split (Section~\ref{sec:backward}), and the normalization bounds (Section~\ref{sec:rounding}). It then adds Proposition~\ref{prop:asr-bridge}, which links these local guarantees to attack success.

\paragraph{Margin error.}
Let $\operatorname{mar}_y(v)=v_y-\max_{j\ne y}v_j$, let $m_{\mathrm{FP32}}=\operatorname{mar}_y(z_{\mathrm{FP32}})$ be the FP32 margin, and let $\hat m=\operatorname{fl}_p(\operatorname{mar}_y(z_p))$ be the computed margin, with arithmetic error at most $\rho$. Since $|\max_ju_j-\max_jv_j|\le\|u-v\|_\infty$, the map $\operatorname{mar}_y$ is 2-Lipschitz in $\|\cdot\|_\infty$, and $\|z_p-z_{\mathrm{FP32}}\|_\infty\le\varepsilon_z$ gives
\begin{equation}
 |\hat m-m_{\mathrm{FP32}}|\le2\varepsilon_z+\rho.
 \label{eq:margin-budget}
\end{equation}
A computed margin whose absolute value exceeds this bound has the sign of the FP32 margin, so the two decisions agree.

\paragraph{Comparisons.}
If $|\hat A-A|\le E_A$ and $|\hat B-B|\le E_B$, then
\begin{equation}
 |(\hat A-\hat B)-(A-B)|\le E_A+E_B,
 \label{eq:comparison-budget}
\end{equation}
so $|\hat A-\hat B|>E_A+E_B$ implies that $\hat A-\hat B$ and $A-B$ have the same sign.

\paragraph{Rounded bookkeeping.}
For Lemma~\ref{prop:bias}, fix for each image all candidate paths the attack may visit, including fallback points. Both procedures share these paths, decisions affect only storage, selection and stopping, the reference procedure retains a verified success once it reaches one, and both apply the same final FP32 verification.
\begin{proof}[Proof of Lemma~\ref{prop:bias}]
A verified success of the inexact procedure is a point $x$ on a shared path with FP32 success. The reference procedure either has already retained a success or reaches $x$, recognizes it and retains it. Every image broken by the inexact procedure is therefore broken by the reference procedure; complementing within the shared set of correctly classified images gives the robust-count inequality. \qed
\end{proof}

\paragraph{Feasible progress.}
\begin{lemma}[Clipped sign step]
\label{lem:gradient-step}
Let $\mathcal X$ be a coordinate box, $x\in\mathcal X$, $\alpha>0$, $\|g_p-\nabla F(x)\|_\infty\le\delta_g$, $d=\Pi_{\mathcal X}(x+\alpha\operatorname{sign}(g_p))-x$, $w_i=|d_i|$ and $D=\{i:\operatorname{sign}(g_{p,i})\ne\operatorname{sign}(\nabla F_i)\}$. Then $D\subseteq\{i:|\nabla F_i|\le\delta_g\}$, and if $\nabla F$ is $\beta$-Lipschitz on the segment,
\[
 F(x+d)-F(x)\ge\sum_i|\nabla F_i|w_i-2\delta_g\sum_{i\in D}w_i-\tfrac{\beta}{2}\sum_iw_i^2.
\]
\end{lemma}
\begin{proof}
If $\nabla F_i>\delta_g$ then $g_{p,i}>0$, and symmetrically, so $D$ lies where $|\nabla F_i|\le\delta_g$. Clipping gives $d_i=w_i\operatorname{sign}(g_{p,i})$ with $0\le w_i\le\alpha$. Then $\nabla F^\top d\ge\sum_i|\nabla F_i|w_i-2\sum_{i\in D}|\nabla F_i|w_i$, and the descent inequality $F(x+d)\ge F(x)+\nabla F^\top d-\beta\|d\|_2^2/2$ completes the bound. For a general feasible $d$, $(\nabla F-g_p)^\top d\ge-\delta_g\|d\|_1$ gives Equation~\eqref{eq:actual-progress}. \qed
\end{proof}
Equation~\eqref{eq:gradient-factors} follows by writing $g_q=J_q^\top v_q+\omega_q$ for $q\in\{p,\mathrm{FP32}\}$ and adding and subtracting $J_p^\top v_{\mathrm{FP32}}$. With straight-through correction the loss factor becomes $Q(v_{\mathrm{FP32}})$, where $Q$ is the conversion into the low-precision graph, so the network and conversion terms remain. Exact forward values do not imply a useful direction: if a positive weight $\lambda$ of a margin $\lambda(x_0-x)$ converts to $Q(\lambda)=0$, the corrected attack sees the exact margin but a zero gradient, and stays at a correctly classified point that a reference step moves past.

\paragraph{Normalization.}
For normal values rounded to nearest, $|\operatorname{fl}_p(a)-a|\le u_p|a|$ \citep{higham2002accuracy}. With fixed statistics, the normalization $b(a)=\gamma(a-\mu)/\sigma+\tau$ is linear, so
\begin{equation}
 |b(a+\Delta a)-b(a)|=\tfrac{|\gamma|}{\sigma}|\Delta a|,
 \label{eq:conditioning}
\end{equation}
and dividing $|\Delta a|\le u|a|$ by $|a-\mu|$ gives Equation~\eqref{eq:kappa}. Fixed statistics describe BatchNorm at inference. LayerNorm computes $\mu$ and $\sigma$ from its input, so Equation~\eqref{eq:conditioning} does not hold for it exactly, but Equation~\eqref{eq:kappa} still bounds the relative error that rounding the input causes at $a-\mu$ up to a factor of about two, since $\mu$ is then computed from rounded inputs. Let the producing operator under policy $q$ store $a_q=Q_q(a+\zeta_q)$, with computation error $|\zeta_q|\le A_q$ and conversion error at most $u_q|a+\zeta_q|$, and let the normalization add at most $\nu_q$. Then
\begin{equation}
 |\tilde b_q-b(a)|\le\tfrac{|\gamma|}{\sigma}\bigl[(1+u_q)A_q+u_q|a|\bigr]+\nu_q.
 \label{eq:operator-budget}
\end{equation}
A promoted path $h$ with $A_h\le A_p$, $u_h\le u_p$, $\nu_h\le\nu_p$ and no low-precision recast before the normalization has the smaller bound. Lipschitz propagation through later blocks, $B_\ell\le K_\ell B_{\ell-1}+\xi_\ell$, turns such local errors into the logit bound $\varepsilon_z$.

\paragraph{From local guarantees to attack success.}
Let $m_\star$ be the exact margin of $f_\theta$.
\begin{proposition}[Discovery and retention]
\label{prop:asr-bridge}
Suppose that, for a reference-success image, the FP32 attack reaches a feasible $x_r$ with $m_{\mathrm{FP32}}(x_r)\le-\eta<0$; the low-precision attack reaches a feasible $x_p$ with $\|x_p-x_r\|\le\delta$; $m_\star$ is $L$-Lipschitz between them and $|m_{\mathrm{FP32}}-m_\star|\le\delta_m$ at both; $\eta>L\delta+2\delta_m$; and the attack recognizes, stores and returns $x_p$. Then the image is a verified success. If $H$ is the set of reference-success images violating these premises, $\mathcal M\subseteq H$ and $\operatorname{ASR}_{\mathrm{FP32}}-\operatorname{ASR}_p\le100|H|/|\mathcal I|$ (in percent).
\end{proposition}
\begin{proof}
$m_{\mathrm{FP32}}(x_p)\le m_\star(x_p)+\delta_m\le m_\star(x_r)+L\delta+\delta_m\le m_{\mathrm{FP32}}(x_r)+L\delta+2\delta_m<0$, so $x_p$ passes FP32 verification, and retention returns it. Every reference success outside $H$ is therefore a low-precision success. \qed
\end{proof}
The premises are sufficient, not necessary: the two attacks may break the same image at distant points. FP32 values supply recognition; discovery within the budget remains an empirical question, which is why the evaluation is paired.

\section{Evaluated models}
\label{app:models}

Table~\ref{tab:model-ids} lists every model of the paper with the identifier under which RobustBench \citep{croce2021robustbench} distributes its pre-trained weights, so that each one can be loaded as released. All are $\ell_\infty$ entries, evaluated at $\epsilon=8/255$ on CIFAR and $4/255$ on ImageNet. The first eleven rows carry the attack-strength and timing results of Section~\ref{sec:evaluation}; PreAct ResNet-18 and ConvNeXt-T appear only in the pilot diagnostics. The last column gives the AutoAttack robust accuracy reported by RobustBench, against which Section~\ref{sec:experimental-settings} checks our FP32 reference.

\begin{table}[!t]
\centering\scriptsize\setlength{\tabcolsep}{2.5pt}
\begin{tabular}{@{}llp{3.9cm}r@{}}
\toprule
Model & Data & RobustBench identifier & AA (\%) \\
\midrule
ResNet-18 & C10 & \texttt{Addepalli2022Efficient\_RN18} & 52.48 \\
ResNet-18 & C100 & \texttt{Addepalli2022Efficient\_RN18} & 27.67 \\
ResNet-50 & C10 & \texttt{Engstrom2019Robustness} & 49.25 \\
WRN-34-10 & C10 & \texttt{Chen2021LTD\_WRN34\_10} & 56.94 \\
WRN-34-10 & C100 & \texttt{Chen2021LTD\_WRN34\_10} & 30.59 \\
XCiT-S12 & C10 & \texttt{Debenedetti2022Light\_\allowbreak XCiT-S12} & 56.14 \\
XCiT-S12 & C100 & \texttt{Debenedetti2022Light\_\allowbreak XCiT-S12} & 32.19 \\
ResNet-18 & ImageNet & \texttt{Salman2020Do\_R18} & 25.32 \\
ResNet-50 & ImageNet & \texttt{Salman2020Do\_R50} & 34.96 \\
WRN-50-2 & ImageNet & \texttt{Salman2020Do\_50\_2} & 38.14 \\
Swin-L & ImageNet & \texttt{Xu2024MIMIR\_Swin-L} & 59.68 \\
PreAct ResNet-18 & C10 & \texttt{Rade2021Helper\_R18\_ddpm} & 57.09 \\
PreAct ResNet-18 & C100 & \texttt{Rade2021Helper\_R18\_ddpm} & 28.88 \\
ConvNeXt-T & ImageNet & \texttt{Singh2023Revisiting\_\allowbreak ConvNeXt-T-ConvStem} & 49.46 \\
\bottomrule
\end{tabular}
\caption{Models and their AutoAttack (AA) robust accuracy in RobustBench.}
\label{tab:model-ids}
\end{table}

\end{document}